\documentclass[10pt,twocolumn,letterpaper]{article}
\usepackage[pagenumbers]{cvpr}
\usepackage[T1]{fontenc}
\usepackage{multirow,colortbl,tabularx,pifont}
\usepackage{placeins}
\definecolor{madrow}{RGB}{218,234,245}
\definecolor{tablebest}{RGB}{210,40,40}
\definecolor{tablesecond}{RGB}{0,138,78}
\newcommand{\cmark}{\textcolor{tablesecond}{\ding{51}}}
\newcommand{\xmark}{\textcolor{tablebest}{\ding{55}}}

\definecolor{cvprblue}{rgb}{0.21,0.49,0.74}
\usepackage[pagebackref,breaklinks,colorlinks,allcolors=cvprblue]{hyperref}
\hypersetup{pdftitle={Mask First, Attribute Second: Training-free Joint Salient and Camouflaged Object Detection},
  pdfauthor={Zhuo Dong, Chenxu Zhang, Lei Zhang}}
\title{Mask First, Attribute Second:\texorpdfstring{\\}{ }Training-free Joint Salient and Camouflaged Object Detection}
\author{Zhuo Dong\textsuperscript{1}, Chenxu Zhang\textsuperscript{1}, Lei Zhang\textsuperscript{1,}\thanks{Corresponding author.}\\
  \textsuperscript{1}School of Microelectronics and Communication Engineering, Chongqing University\\[-1pt]
  Chongqing 400044, China\\[-1pt]
  {\small\ttfamily\hypersetup{urlcolor=black}\href{mailto:zhuodong@stu.cqu.edu.cn}{zhuodong@stu.cqu.edu.cn}}\\[-2pt]
  {\small\ttfamily\hypersetup{urlcolor=black}\{\href{mailto:zhangchenxu@cqu.edu.cn}{zhangchenxu}, \href{mailto:leizhang@cqu.edu.cn}{leizhang}\}@cqu.edu.cn}}
\makeatletter
\patchcmd{\@maketitle}{\vskip .375in}{\vskip 7pt}{}{\PackageError{mad}{Cannot adjust title spacing}{}}
\patchcmd{\@maketitle}{\begin{center}}{\begin{center}\vspace*{-20pt}}{}{\PackageError{mad}{Cannot position title}{}}
\patchcmd{\@maketitle}{\vspace*{12pt}}{\vspace*{1pt}}{}{\PackageError{mad}{Cannot adjust space below affiliations}{}}
\makeatother
\begin{document}
\raggedbottom
\setcounter{footnote}{1}
\maketitle
\suppressfloats[t]
\begin{abstract}
Joint salient and camouflaged object detection (JSCOD) aims to identify objects with distinct visual attributes using a unified model. However, existing methods typically rely on extensive annotations and require a predefined task during inference to activate task-specific predictions. In this paper, we propose Mask-Attribute Decoupling (MAD), a training-free framework to decouple the JSCOD task into task-agnostic foreground segmentation and context-guided attribute recognition. First, we propose Dual-Evidence Mask Selection (DEMS), which collects diverse mask candidates from multi-modal foundation models with multiple prompts, and then selects the optimal foreground mask based on complementary evidence. A multi-cue scoring module is designed to evaluate mask quality based on comprehensive scoring, while a reliability-guided re-ranking module is proposed to evaluate mask reliability based on external statistical priors. Second, we propose Relation-Grounded Attribute Assignment (RGAA), which constructs a reference bank to capture relation between object and context, and then assigns attributes to each foreground instance through reference matching. Extensive experiments demonstrate that the proposed training-free method effectively detects salient and camouflaged objects without a predefined task, achieving competitive performance compared to training-based methods.
\end{abstract}

\begin{figure}[t]
  \centering
  \includegraphics[width=0.97\linewidth]{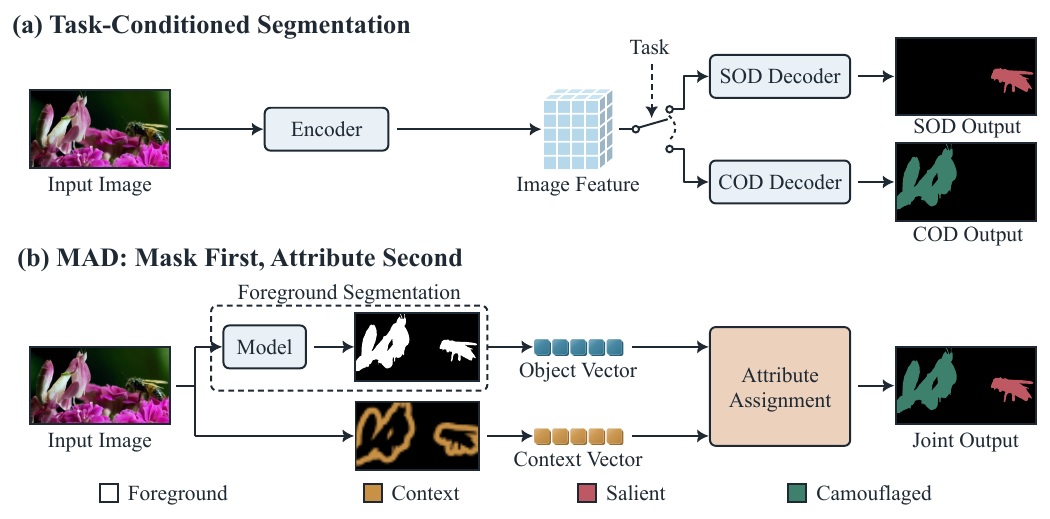}
  \caption{\textbf{Conceptual comparison between task-conditioned segmentation and MAD.} (a) Task-conditioned segmentation produces attribute-specific masks under a predefined SOD or COD task. The two masks illustrate outputs obtained under different task conditions. (b) MAD first obtains task-agnostic foreground masks and then assigns salient or camouflaged attributes using image context and labeled references.}
  \label{fig:teaser}
\end{figure}
\section{Introduction}
\label{sec:introduction}

Salient object detection (SOD)~\cite{liu2021visual,zhuge2022salient,gao2024multi} identifies objects that attract visual attention, whereas camouflaged object detection (COD) ~\cite{fan2020camouflaged,mei2021camouflaged,pang2022zoom}  targets objects that resemble their surroundings in color, texture, or structure. In real-world scenes, salient objects and camouflaged objects may appear individually or coexist within the same image. Joint salient and camouflaged object detection (JSCOD) seeks to detect both types of object within a unified framework, enabling more comprehensive object perception.

Existing studies have explored various strategies to unify SOD and COD. Some methods~\cite{luo2024vscode,luo2025vscode} use shared architectures with task-specific prompts to produce predictions for different tasks. Others~\cite{liu2025seamless,liu2026self} explore unified segmentation of salient and camouflaged objects without requiring predefined task labels. Recent approaches~\cite{yin2024key,zhou2025rethinking} further incorporate attribute judgment or explicitly model attribute relationships to distinguish the two types of objects within a unified framework. Despite these advances, existing methods typically rely on extensive annotated data to learn task-related representations and predictions. Moreover, task-conditioned methods require the target task to be specified during inference, limiting their flexibility when object attributes are unknown or when different types of objects coexist, as illustrated in Fig.~\ref{fig:teaser}(a).

Recent advances in visual and multi-modal foundation models~\cite{bai2025qwen3, kirillov2023segment, oquab2023dinov2, liu2024improved, wang2025internvl3} offer a promising alternative, providing general visual understanding and segmentation capabilities. These models have been explored in SOD~\cite{zhao2026time} and COD~\cite{du2025upgen, du2026ra} methods, demonstrating their potential in training-free foreground detection. However, these approaches are designed to detect objects with a particular visual attribute, making it challenging to extend them directly to JSCOD. Moreover, since saliency and camouflage are highly dependent on the visual relationship between an object and its surroundings, applying foundation models directly to JSCOD via attribute-conditioned text prompts may introduce uncertainty in the attribute understanding, which could interfere with foreground localization and lead to missed or false detections.

To address these limitations, we propose Mask-Attribute Decoupling (MAD), a training-free framework that follows a "mask first, attribute second" strategy. As shown in Fig.~\ref{fig:teaser}(b), MAD decouples JSCOD into task-agnostic foreground segmentation and context-guided attribute recognition, allowing both types of objects to be processed without a predefined task. Specifically, MAD first identifies foreground objects through a mask selection process, and then distinguishes between salient and camouflaged instances based on their relationships with the surrounding context.
To achieve reliable foreground segmentation, we introduce \textit{Dual-Evidence Mask Selection (DEMS)}, which collects diverse mask candidates through multiple prompts and selects the optimal mask using complementary evidence. Specifically, a multi-cue scoring module is designed to evaluate mask quality based on foreground matching, spatial consistency, and prompt consistency. In addition, a reliability-guided re-ranking module is introduced to evaluate mask reliability based on external statistical priors.
To achieve accurate attribute assignment, we develop       \textit{Relation-Grounded Attribute Assignment (RGAA)}. Since saliency and camouflage depend on the visual relationship between an object and its surroundings, RGAA constructs a reference bank to capture object appearance, local context, and object-context relationships. Then, RGAA assigns attributes to the selected foreground instances through relation-grounded reference matching.

Our contributions are summarized as follows:

\begin{itemize}
\item We propose MAD, a training-free framework that decouples JSCOD into foreground segmentation and attribute assignment, enabling task-agnostic joint detection.
\item We introduce DEMS, which integrates multi-cue mask quality assessment with mask reliability evaluation derived from external statistical priors to select the optimal foreground mask.
\item We develop RGAA, which uses reference object-context relationships and semantic guidance to assign salient or camouflaged attributes to foreground instances.
\item Experimental results demonstrate that MAD enables effective joint detection, achieving competitive performance compared to training-based methods.
\end{itemize}

\section{Related Work}
\label{sec:related}
\subsection{Salient Object Detection}
Salient object detection segments visually prominent objects. VST~\cite{liu2021visual} models long-range dependencies with a transformer, while EDN~\cite{wu2022edn} strengthens global localization through extreme downsampling. ICON~\cite{zhuge2022salient} promotes object integrity through part-whole feature agreement, and PGNet~\cite{xie2022pyramid} combines transformer and CNN features for high-resolution prediction. MDSAM~\cite{gao2024multi} adapts SAM with multi-scale features and detail enhancement. Samba~\cite{he2025samba} uses saliency-guided state-space modeling to preserve spatial continuity. MAD instead uses frozen models to select foreground masks for both salient and camouflaged objects.

\subsection{Camouflaged Object Detection}
Camouflaged object detection recovers objects that resemble their surroundings. ZoomNet~\cite{pang2022zoom} integrates mixed-scale cues, FEDER~\cite{he2023camouflaged} combines feature decomposition with edge reconstruction, and CamoFormer~\cite{yin2024camoformer} uses masked separable attention. ICEG~\cite{he2024strategic} uses internal coherence and edge guidance to improve segmentation completeness and boundary accuracy.

Training-free methods use pretrained models with additional inference guidance. EASE~\cite{du2025shift} retrieves environmental prototypes and inverts the resulting evidence to locate camouflage. RA-COD~\cite{du2026ra} retrieves object prototypes and refines predictions from pixels to regions. RDVP-MSD~\cite{yin2025stepwise} combines region-constrained prompts with prediction consistency. DSS~\cite{yang2026discover} expands discovery through visual clustering and uses an MLLM for candidate selection. MAD selects foreground masks for both object types by combining multi-cue scoring with reference-based reliability estimates.

\subsection{Joint Detection}
Joint salient and camouflaged object detection aims to locate and distinguish both object types using a unified model. VSCode~\cite{luo2024vscode} learns domain and task prompts while retaining separate binary predictions. CDP~\cite{liu2025seamless} learns common foreground without a task input, but does not distinguish attributes in its output. DVNet~\cite{yin2024key} pairs segmentation with a learned saliency/camouflage judgment branch. USCNet~\cite{zhou2025rethinking} models inter- and intra-sample attribute relationships for joint prediction in unconstrained scenes. MAD decouples foreground mask selection from attribute assignment without additional model training. Reference statistics guide mask selection, while object--context matching and an MLLM semantic prior guide attribute assignment.

\begin{figure*}[!t]
\centering
\includegraphics[width=0.95\textwidth]{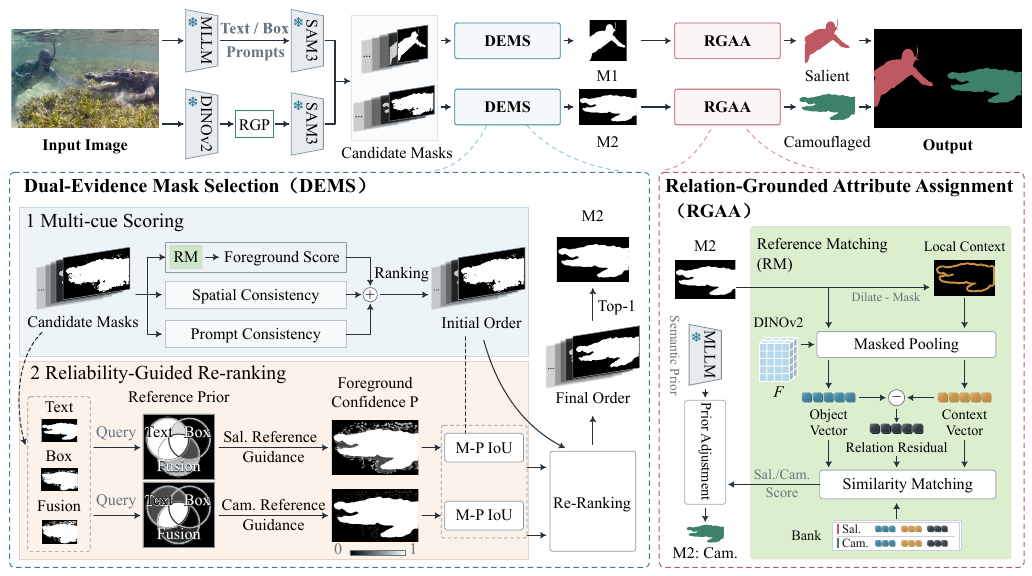}
\caption{\textbf{Overview of MAD.}
The MLLM provides text and box prompts.
Relation-guided prompting (RGP) generates additional box and point prompts through reference matching, as illustrated in Fig.~\ref{fig:bank-rm}.
SAM 3 uses these prompts to generate diverse candidate masks.
MAD selects foreground masks with DEMS and assigns each instance an attribute with RGAA.
Multi-cue scoring establishes a ranking, which is refined by comparing candidate masks with reference-derived foreground confidence maps using M-P IoU.
RGAA compares object, context, and relationship features with the reference bank and incorporates an MLLM semantic prior.}
\label{fig:overview}
\end{figure*}
\section{Method}\label{method}
\subsection{Framework Overview}\label{framework-overview}
Mask-Attribute Decoupling (MAD) decouples foreground mask selection and attribute assignment for JSCOD. Given an input image, MAD assigns each pixel a salient, camouflaged, or background label. As shown in~\cref{fig:overview}, Dual-Evidence Mask Selection (DEMS) combines multi-cue scoring with reliability-guided re-ranking to select foreground masks. Relation-Grounded Attribute Assignment (RGAA) then assigns each selected instance a salient or camouflaged attribute by matching object, local-context, and relationship features against a labeled reference bank (detailed in Sec.~\ref{relation-grounded-attribute-assignment}).\par
MAD uses a pretrained multimodal large language model (MLLM), SAM 3, and DINOv2. The MLLM provides target descriptions, bounding boxes, and a semantic prior for attribute assignment. SAM 3 generates candidate masks from text, box, and point prompts. DINOv2 extracts visual features for relation-guided prompting, mask scoring, and attribute assignment.

\subsection{Dual-Evidence Mask Selection}\label{dual-evidence-mask-selection}
DEMS uses two types of evidence to select a foreground mask for each target from among multiple candidate objects. Multi-cue scoring derives an initial ranking by evaluating mask quality. Subsequently, reliability-guided re-ranking uses reference statistics to compare the selected mask with alternative candidates, thereby optimizing the selection results.

\subsubsection{Multi-Prompt Mask Generation}\label{multi-prompt-mask-generation}
\hspace*{\parindent}\textbf{MLLM prompts.} Given an input image \(I\), the MLLM produces target descriptions and bounding boxes. SAM 3 can use text prompts, box prompts, or a combination of both to generate text masks, box masks, and text-box masks. Given fixed area constraints, we construct an independent fusion mask by adding spatially consistent box-mask regions to the effective text mask.\par

\begin{figure}[t]
\centering
\includegraphics[width=\linewidth]{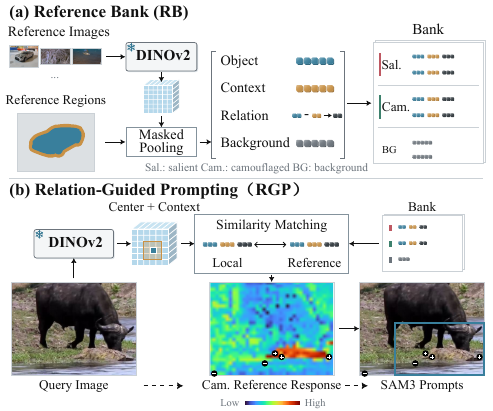}
\caption{\textbf{(a) Reference bank construction.} The constructed reference bank contains rich features derived from the object, local context, and background. \textbf{(b) Relation-guided prompting.} A local window slides across the feature map to match the center feature, surrounding context, and their relationship against the bank.
The matching scores form a spatial response map, which is used to generate box prompts and point prompts for SAM 3.}
\label{fig:bank-rm}
\end{figure}

\textbf{Relation-guided prompting (RGP).}
Text and box prompts may miss targets or produce masks that include background.
As shown in Fig.~\ref{fig:bank-rm}(b), we generate additional box and point prompts by matching local DINOv2 features against the reference bank (detailed in Sec.~\ref{relation-grounded-attribute-assignment}).
For each foreground reference class, we construct a spatial response map by combining object, context, and relationship similarities.
We subtract weighted similarities to background and opposite-class object references to suppress regions that do not support this class.
High-response regions provide proposal boxes and positive points.
Background or opposite-class evidence outside these regions provides negative points.
SAM 3 uses these prompts to generate additional candidate masks.

\subsubsection{Multi-cue Scoring}\label{multi-cue-scoring}
We evaluate each candidate mask \(M\) for target \(i\) using three cues. Foreground matching assesses whether the region resembles foreground rather than background. Spatial consistency measures alignment between the candidate and target bounding boxes. Prompt consistency measures support from other predictions.\par

\textbf{Foreground matching.}
We use reference matching (RM) to compare each candidate with salient, camouflaged, and background references from the bank (detailed in Sec.~\ref{relation-grounded-attribute-assignment}).
We denote the salient and camouflaged classes by Sal.\ and Cam., respectively.
Let \(b(M)\) denote the average of the \(K\) highest cosine similarities between the candidate object feature \(o(M)\) and the background features.
Using the reference matching scores in Eq.~\eqref{eq:reference-matching}, we compute the foreground score \(f(M)\) as:
\begin{equation}\label{eq:foreground-score} f(M)=\max_{a\in\{\text{Sal.},\text{Cam.}\}}v_a(M)-b(M). \end{equation}
A candidate receives a higher score when it matches foreground references more closely than background references. We use the maximum of the salient and camouflaged matching scores to assess foreground support.\par

\textbf{Spatial consistency.} A foreground candidate may still correspond to the wrong target. We therefore compare its bounding box \(B_M\) with the target box \(B_i\) and compute the spatial consistency score \(u_i(M)\) as follows:
\begin{equation}\label{eq:spatial-consistency} u_i(M)=\alpha\operatorname{IoU}(B_M,B_i)+(1-\alpha)e^{-\kappa\parallel\mu_M-\mu_i\parallel_2/d_I}, \end{equation}
where \(\mu_M\) and \(\mu_i\) are the centers of the candidate and target boxes, respectively, and \(d_I\) is the image diagonal. The two terms measure box overlap and center proximity, respectively. The parameter \(\alpha\) balances their contributions, while \(\kappa\) controls how quickly the center-proximity term decreases with distance.\par

\textbf{Prompt consistency.} Prompt consistency measures agreement between a candidate mask and predictions from different prompt types. We treat repeated Text predictions as one group and repeated Box predictions as another. Fusion does not constitute an independent prompt group because it is derived from Text and Box predictions.\par

\textbf{Candidate score.} We combine foreground matching, spatial consistency, and prompt consistency with two additional adjustments.
The score \(s_i(M)\) for assigning candidate mask \(M\) to target \(i\) is defined as follows:
\begin{equation}
\label{eq:candidate-score}
\begin{aligned}
s_i(M) ={}& f(M) + \lambda_u u_i(M) + \lambda_g g_i(M)\\
&+ \lambda_q q_i(M) + \lambda_h h_i(M).
\end{aligned}
\end{equation}
Here, \(g_i(M)\) measures agreement among prompt predictions.
The weights \(\lambda_u\), \(\lambda_g\), \(\lambda_q\), and \(\lambda_h\)
control the contributions of spatial consistency, prompt agreement,
SAM mask quality, and source-specific score adjustments, respectively. The term \(q_i(M)\) uses SAM 3 quality estimates to favor candidates with higher estimated mask quality. The term \(h_i(M)\) retains supported candidates despite low reference matching scores. It adds a fixed bonus when a candidate is assigned to its original target and sets minimum scores for supported direct predictions. Further details are provided in the \textbf{supplementary material}.\par

\textbf{Candidate assignment.} Selecting a mask independently for each target may assign the same candidate to multiple targets. We therefore select candidates jointly to maximize the sum of their assignment scores. We enforce one-to-one candidate-target assignments and provide a zero-score option for unmatched targets. If selected masks conflict, we exclude the lower-scoring assignment and repeat the candidate assignment. Further details are provided in the \textbf{supplementary material}.

\subsubsection{Reliability-guided Re-ranking}\label{reliability-guided-re-ranking}
Prompt combinations with the same vote count can differ in foreground reliability. We therefore estimate the foreground probability of each joint prediction pattern from annotated reference images and use the resulting confidence maps to re-rank candidate masks.\par

\textbf{Prompt prediction patterns.} Let \(M_T\), \(M_B\), and \(M_F\) denote the Text, Box, and Fusion masks for the same target. Each mask casts a binary foreground vote at pixel \(x\). We define their joint prediction pattern \(z(x)\) as follows:
\begin{equation}\label{eq:voting-pattern} z(x)=\left(M_T(x),M_B(x),M_F(x)\right)\in\{0,1\}^{3}. \end{equation}
The eight possible patterns preserve both the number of votes and their prompt sources. For example, \((1,0,1)\) and \((0,1,1)\) each contain two foreground votes, but represent different prompt combinations and have separate reliability estimates.\par

\textbf{Reference lookup.} We construct a probability table for each reference class \(a \in \{\text{Sal.},\text{Cam.}\}\). For reference class \(a\), the table entry \(\pi_a(z)\) estimates the probability that a pixel with voting pattern \(z\) belongs to the target foreground. Table construction is detailed in the \textbf{supplementary material}. For the current target, we obtain the foreground confidence \(p_a(x)\) by lookup as:
\begin{equation}
\label{eq:foreground-confidence}
p_a(x) = \pi_a\left(z(x)\right).
\end{equation}

Applying the salient and camouflaged reference tables to the same prompt predictions yields two foreground confidence maps, \(p_{\text{Sal.}}(x)\) and \(p_{\text{Cam.}}(x)\), respectively.\par
We compare candidate masks using both maps. For each candidate mask \(M\), we measure its overlap with each continuous foreground confidence map \(p_a(x)\) using the mask-probability IoU (M-P IoU) score \(J_a(M)\) as follows:
\begin{equation}\label{eq:mp-iou} J_a(M)=\frac{\sum_{x\in\Omega}M(x)p_a(x)}{\sum_{x\in\Omega}\left[M(x)+p_a(x)-M(x)p_a(x)\right]}. \end{equation}
Here, \(\Omega\) denotes the full image grid, \(M\) is binary, and \(p_a(x)\in[0,1]\). The numerator sums foreground confidence inside the mask, while the denominator includes the mask area and foreground confidence outside it. The score penalizes both unsupported mask regions and missed foreground. We skip comparisons when a required reference probability is unavailable.\par

\textbf{Priority update.} Let \(A\) denote the initially selected candidate and \(B\) an eligible alternative for the same target. We require \(B\) to score higher than \(A\) under both reference maps. We define the gain \(\Delta(A,B)\) as the smaller of the two M-P IoU improvements as follows:
\begin{equation}\label{eq:reranking-gain} \Delta(A,B)=\min_{a\in\{\text{Sal.},\text{Cam.}\}}\left[J_a(B)-J_a(A)\right]. \end{equation}
A positive \(\Delta(A,B)\) means that both reference maps support replacing \(A\) with \(B\). Among all eligible pairs in the current assignment, we select the pair with the largest positive gain, swap their priorities once, and repeat the candidate assignment. If no pair improves both scores, we retain the original ranking.
\begin{table*}[!t]
\centering
\caption{Joint segmentation on USC12K. A/B/C denote salient-only, camouflage-only, and coexistence scenes. \textcolor{tablebest}{Red}/\textcolor{tablesecond}{green} mark the best/second-best values. The suffix W denotes a workshop.}
\label{tab:joint}
\begingroup
\fontsize{8.5}{10}\selectfont
\setlength{\tabcolsep}{1.7pt}
\renewcommand{\arraystretch}{1.12}
\begin{tabularx}{\linewidth}{c|l|c|c|>{\centering\arraybackslash}X|>{\centering\arraybackslash}X|*{2}{>{\centering\arraybackslash}X}|*{5}{>{\centering\arraybackslash}X}}
\toprule
\multirow{2}{*}{Task}&\multirow{2}{*}{Model}&\multirow{2}{*}{Venue}&\multirow{2}{*}{\shortstack{Updated\\params. (M)$\downarrow$}}&Scene A&Scene B&\multicolumn{2}{c|}{Scene C}&\multicolumn{5}{c}{Overall}\\
\cline{5-13}
&&&&IoU$_S\uparrow$&IoU$_C\uparrow$&IoU$_S\uparrow$&IoU$_C\uparrow$&IoU$_S\uparrow$&IoU$_C\uparrow$&mIoU$\uparrow$&mAcc$\uparrow$&CSCS$\downarrow$\\
\hline\hline

\multirow{6}{*}{SOD}&MSFNet~\cite{zhang2021auto}&MM'21&28&70.14&54.78&69.92&36.64&66.69&45.89&69.40&79.77&9.90\\
&VST~\cite{liu2021visual}&ICCV'21&43&68.14&49.82&61.61&22.56&63.18&38.45&65.55&74.77&11.30\\
&EDN~\cite{wu2022edn}&TIP'22&43&71.59&57.94&69.37&37.70&68.00&48.27&70.70&80.60&9.23\\
&PGNet~\cite{xie2022pyramid}&CVPR'22&73&74.69&57.31&71.94&37.21&70.72&48.78&71.82&80.76&7.71\\
&ICON~\cite{zhuge2022salient}&TPAMI'22&32&68.09&50.57&67.48&30.65&65.86&45.53&68.99&79.53&10.24\\
&MDSAM~\cite{gao2024multi}&MM'24&14&72.96&56.16&67.21&36.06&69.67&49.05&71.67&82.92&10.21\\
\hline
\multirow{10}{*}{COD}&PFNet~\cite{mei2021camouflaged}&CVPR'21&47&69.07&52.83&67.20&32.81&65.73&43.76&68.30&78.00&10.04\\
&ZoomNet~\cite{pang2022zoom}&CVPR'22&33&74.11&51.12&66.79&29.69&66.43&43.28&68.35&77.72&8.88\\
&FEDER~\cite{he2023camouflaged}&CVPR'23&44&74.35&58.04&67.66&32.26&68.65&46.46&70.32&81.27&10.01\\
&PRNet~\cite{hu2024efficient}&TCSVT'24&13&76.10&61.54&60.10&32.16&68.68&50.88&71.87&82.89&8.40\\
&ICEG~\cite{he2024strategic}&ICLR'24&100&73.67&68.38&68.43&44.33&69.22&58.71&74.68&83.53&8.16\\
&CamoDiffusion~\cite{chen2024camodiffusion}&AAAI'24&72&75.01&59.39&53.49&45.03&63.49&52.80&70.70&77.73&7.73\\
&CamoFormer~\cite{yin2024camoformer}&TPAMI'24&71&75.88&66.19&\textcolor{tablesecond}{73.33}&44.14&\textcolor{tablesecond}{71.86}&56.09&74.81&84.17&\textcolor{tablesecond}{7.57}\\
&PGT~\cite{wang2024camouflaged}&CVIU'24&68&72.75&61.51&70.01&41.21&71.46&56.83&75.03&83.35&9.09\\
&SAM-Adapter~\cite{chen2023sam}&ICCVW'23&4.11&\textcolor{tablesecond}{78.90}&67.69&68.19&27.73&70.66&52.69&73.38&83.35&10.28\\
&SAM2-Adapter~\cite{chen2024sam2}&ICLRW'25&4.36&78.75&70.28&69.01&38.20&71.42&56.71&74.98&\textcolor{tablesecond}{84.74}&9.12\\
\hline
\multirow{3}{*}{Unified}&EVP~\cite{liu2023explicit}&CVPR'23&4.95&75.85&59.81&71.41&37.64&70.30&50.36&72.16&79.96&8.67\\
&VSCode~\cite{luo2024vscode}&CVPR'24&60&76.04&60.31&72.58&39.46&71.08&55.14&74.17&84.01&8.17\\
&USCNet~\cite{zhou2025rethinking}&ICCV'25&4.04&\textcolor{tablebest}{79.70}&\textcolor{tablebest}{74.99}&\textcolor{tablebest}{74.80}&45.73&\textcolor{tablebest}{75.57}&\textcolor{tablesecond}{61.34}&\textcolor{tablebest}{78.03}&\textcolor{tablebest}{87.92}&\textcolor{tablebest}{7.49}\\
\hline
\rowcolor{madrow}
\cellcolor{white}&MAD (Qwen3-VL)&--&0&77.58&\textcolor{tablesecond}{74.29}&58.06&\textcolor{tablebest}{53.99}&65.54&\textcolor{tablebest}{64.22}&\textcolor{tablesecond}{75.50}&83.55&8.17\\
\noalign{\vskip 1.2pt}
\rowcolor{madrow}
\cellcolor{white}&MAD (LLaVA)&--&0&72.32&65.64&60.62&39.21&61.05&54.89&70.81&79.14&11.43\\
\noalign{\vskip 1.2pt}
\rowcolor{madrow}
\cellcolor{white}\multirow{-3}{*}[1.2pt]{\shortstack{Training-\\free}}&MAD (InternVL)&--&0&73.37&70.54&60.58&\textcolor{tablesecond}{49.11}&64.61&60.65&73.90&81.09&8.22\\
\bottomrule
\end{tabularx}
\endgroup

\end{table*}

\subsection{Relation-Grounded Attribute Assignment}\label{relation-grounded-attribute-assignment}\label{reference-bank}
RGAA determines whether each foreground instance selected by DEMS is salient or camouflaged. It computes a reference matching score for each attribute and incorporates the MLLM prediction as an additional semantic prior.\par

\textbf{Reference bank (RB).}
As illustrated in Fig.~\ref{fig:bank-rm}(a), we construct the reference bank from annotated training images before inference.
The bank stores object, local context, and relationship features with salient or camouflaged labels, together with background features.
It supports relation-guided prompting, foreground scoring, and attribute assignment.\par

\textbf{Reference matching (RM).}
We extract three features from the normalized DINOv2 feature map \(F\) using mask \(M\). The object feature \(o(M)\), local context feature \(c(M)\), and relationship feature \(r(M)\) are computed as follows:
\begin{equation}\label{eq:features} \begin{matrix} o(M)=\mathcal{N}\left(\operatorname{pool}(F,M)\right),\\ c(M)=\mathcal{N}\left(\operatorname{pool}(F,C(M))\right),\\ r(M)=\mathcal{N}\left(o(M)-c(M)\right), \end{matrix} \end{equation}
where \(\operatorname{pool}\) averages features within the specified region, and \(\mathcal{N}\) applies \(\ell_2\) normalization. The context ring \(C(M)=\operatorname{dilate}(M)-M\) covers the area surrounding the mask while excluding its interior. The relationship feature represents the difference between the object and its context. Reference and candidate masks use the same feature definitions.\par

\textbf{Similarity matching.}
 We compare each candidate with both reference classes and compute the matching score \(v_a(M)\) for \(a\in\{\text{Sal.},\text{Cam.}\}\) as follows:
\begin{equation}\label{eq:reference-matching} v_a(M)=\frac{k_a^o(M)+\lambda_c k_a^c(M)+\lambda_r k_a^r(M)}{1+\lambda_c+\lambda_r}. \end{equation}
For each feature type, we compare the candidate feature with reference features of the same type and class, then average the \(K\) highest cosine similarities. This gives \(k_a^o(M)\), \(k_a^c(M)\), and \(k_a^r(M)\) for object, context, and relationship features, respectively. Retrieval is performed independently for each feature type, so the three comparisons may use different reference instances. The score combines these similarities with weights \(1\), \(\lambda_c\), and \(\lambda_r\). If a feature is unavailable, we omit its similarity term from the numerator and its corresponding weight from the denominator. Further details are provided in the \textbf{supplementary material}.\par
For each selected mask \(M\), we compute the salient and camouflaged reference matching scores \(v_{\text{Sal.}}(M)\) and \(v_{\text{Cam.}}(M)\). Both scores use the feature definitions in Eq.~\eqref{eq:features} and the matching rule in Eq.~\eqref{eq:reference-matching}.\par

\textbf{Semantic prior.} We use the attribute prediction and reported confidence of the MLLM to complement visual reference matching. Let \(\tilde{a}\) denote the MLLM-predicted attribute and \(c \in [0,1]\) its reported confidence. We use \(c\) to increase the reference matching score of the predicted attribute while leaving the other score unchanged. The adjusted attribute score \(\tilde{v}_a(M)\) is defined as:
\begin{equation}\label{eq:attribute-score} \tilde{v}_a(M)=v_a(M)+\eta\,\mathbf{1}[a=\tilde{a}]\,[2c-1]_+. \end{equation}
Here, \([t]_+=\max(0,t)\). The indicator $\mathbf{1}[a=\tilde a]$ restricts the bonus to the MLLM-predicted attribute $\tilde a$. The bonus is zero when confidence $c\leq0.5$. For $c>0.5$, it increases linearly with $c$ and reaches its maximum value $\eta$ at $c=1$.\par

\textbf{Attribute assignment.} We first choose the attribute with the higher score after incorporating the MLLM semantic prior. If this choice differs from the MLLM prediction, we retain the MLLM prediction only when all three conditions are satisfied. The MLLM confidence and the spatial consistency between its target and the selected mask must meet their respective thresholds. The gap between the two attribute scores must also remain within the allowed margin. Otherwise, we keep the attribute with the higher score. Further details are provided in the \textbf{supplementary material}. The selected masks and their assigned attributes form the final joint segmentation. 
\section{Experiments}
\label{sec:experiments}
\subsection{Experimental Setup}
\label{sec:settings}

\textbf{Dataset and metrics.} USC12K~\cite{zhou2025rethinking} contains 8,400 training and 3,600 test images. Its four scene types contain salient objects, camouflaged objects, both types, or neither type. We sum confusion matrices on the official 352 $\times$ 352 grid. Foreground IoU merges the S/C labels. Joint metrics include S/C IoU, three-class mIoU, mean class accuracy (mAcc), and camouflage-saliency confusion score (CSCS). CSCS averages the proportion of opposite-attribute pixels in each predicted foreground class. Co-S and Co-C are the IoUs for the two attributes in coexistence scenes. Overall scores cover all four scene types. All values are percentages, and lower CSCS is better.

\textbf{Implementation and protocol.} All model weights in MAD remain frozen. MAD uses Qwen3-VL-8B-Instruct~\cite{bai2025qwen3}, SAM 3~\cite{carion2026sam}, and DINOv2 ViT-L/14 with registers~\cite{darcet2024vision,oquab2023dinov2}. We construct a reference bank and estimate the reliability prior from the training set. We also test LLaVA-1.5-13B~\cite{liu2024improved} and InternVL3.5-8B~\cite{wang2025internvl3} in place of Qwen3-VL. SAM 3, DINOv2, the bank, the prior estimated using Qwen3-VL, and all thresholds remain fixed. For joint detection, conventional SOD and COD models are adapted to predict three classes, corresponding to salient objects, camouflaged objects, and background. These models are trained on the USC12K training split with a softmax output layer and cross-entropy loss. Task-prompted methods such as VSCode and EVP generate separate SOD and COD predictions, which are then merged. At overlapping pixels, the class with the higher prediction score is selected. The training-free baselines use different reference data. In our evaluation, RAG-SEG~\cite{liu2025first} uses USC12K training references. We evaluate all-target foreground and camouflaged-object segmentation.

\begin{figure*}[t]
\centering\includegraphics[width=\textwidth]{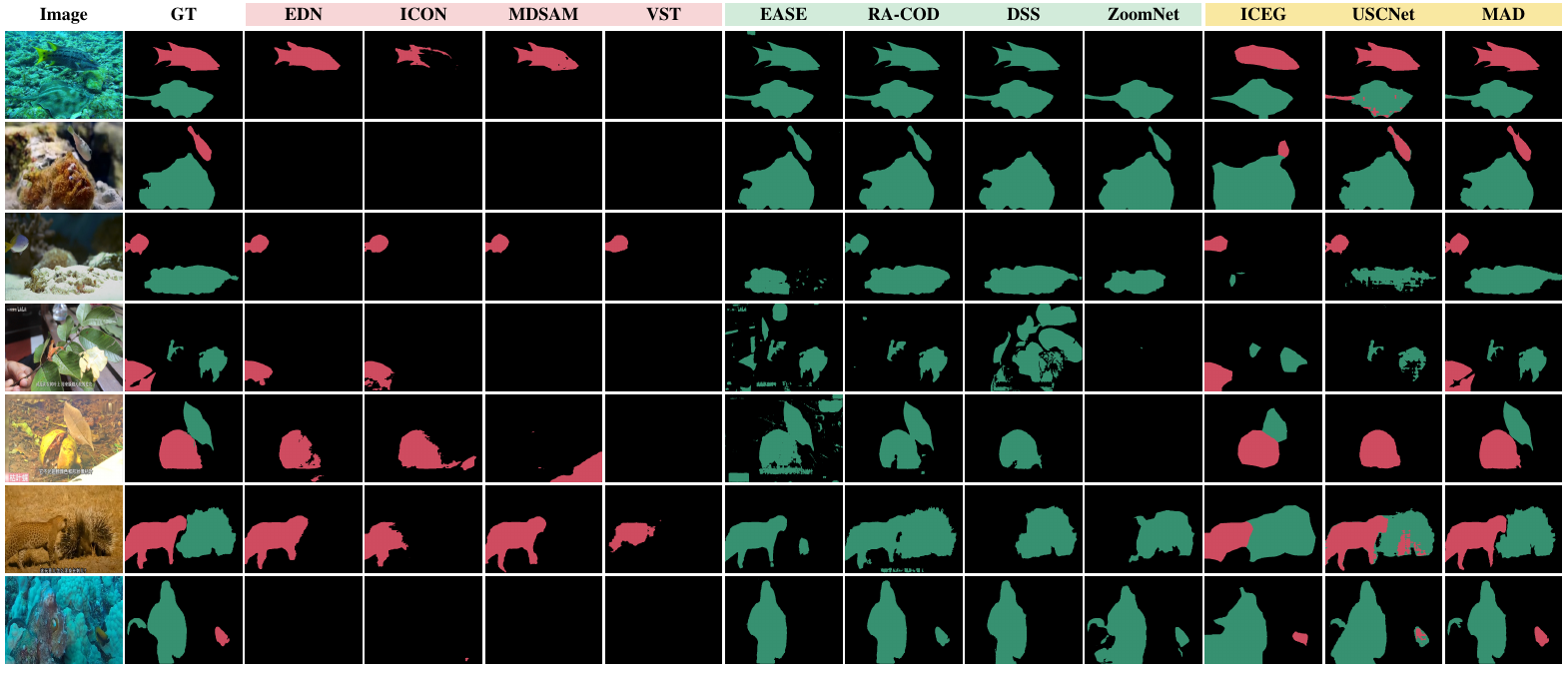}
\caption{\textbf{Qualitative comparisons in coexistence scenes.} \textcolor{tablebest}{SOD} and \textcolor{tablesecond}{COD} columns show salient and camouflaged predictions; \textcolor[RGB]{184,137,0}{JSCOD} columns show joint outputs. Header colors distinguish these groups. Pink and green masks denote salient and camouflaged objects.}
\label{fig:qualitative}
\end{figure*}

\subsection{Comparison With SOTA Methods}
\textbf{Joint detection.} Tab.~\ref{tab:joint} shows that MAD achieves competitive joint detection performance and the highest camouflaged-object IoU in both overall and coexistence scenes. This improvement is important for JSCOD, which requires distinguishing salient from camouflaged objects when both occur in the same image. MAD also approaches USCNet in joint mIoU. These results demonstrate the effectiveness of the decoupled framework.

\textbf{Training-free segmentation.} Tab.~\ref{tab:binary} shows the evaluation of foreground recovery and camouflaged-object segmentation. MAD achieves higher overall foreground IoU than RAG-SEG through stronger performance in scenes A and B. Compared with RA-COD, MAD performs similarly in camouflage-only scenes but substantially improves camouflaged-object segmentation in coexistence scenes. These results show that MAD improves camouflaged-object segmentation when both object types are present.

\begin{table}[!t]
\centering
\caption{Quantitative comparison with training-free methods on the USC12K test set. The upper part reports foreground IoU for salient and camouflaged objects combined, while the lower part reports camouflaged-object IoU. All scores are expressed as percentages (\%). The best results are shown in \textbf{bold}.}
\label{tab:binary}
\small
\setlength{\tabcolsep}{3pt}
\begin{tabular*}{\linewidth}{@{\extracolsep{\fill}}l|r|r|r|r}
\toprule
\multicolumn{5}{l}{\textit{All-target foreground IoU}}\\
Method & A$\uparrow$ & B$\uparrow$ & C$\uparrow$ & All$\uparrow$\\
\hline\hline
RAG-SEG~\cite{liu2025first}&78.50&69.11&\textbf{71.42}&73.09\\
MAD&\textbf{83.07}&\textbf{79.20}&67.44&\textbf{75.74}\\
\hline
\multicolumn{5}{l}{\textit{Camouflaged-object IoU}}\\
\multicolumn{2}{l|}{Method} & B$\uparrow$ & C$\uparrow$ & All$\uparrow$\\
\hline\hline
\multicolumn{2}{l|}{EASE~\cite{du2025shift}}&72.66&25.01&29.71\\
\multicolumn{2}{l|}{RA-COD~\cite{du2026ra}}&74.19&28.08&34.17\\
\multicolumn{2}{l|}{RDVP-MSD~\cite{yin2025stepwise}}&60.00&19.10&22.63\\
\multicolumn{2}{l|}{DSS~\cite{yang2026discover}}&51.56&15.99&16.46\\
\multicolumn{2}{l|}{MAD}&\textbf{74.29}&\textbf{53.99}&\textbf{64.22}\\
\bottomrule
\end{tabular*}

\end{table}

\begin{table}[!t]
\centering
\caption{Quantitative comparison between direct MLLM--SAM~3 composition (Direct) and MAD across three MLLMs on USC12K. All scores are expressed as percentages (\%).}
\label{tab:composition}
\begingroup
\fontsize{8.5}{10}\selectfont
\setlength{\tabcolsep}{2pt}
\renewcommand{\arraystretch}{1.13}
\begin{tabularx}{\linewidth}{
l|l|c
@{\hspace{7pt}}
*{4}{>{\centering\arraybackslash}X}
}
\toprule
MLLM & Pipeline & \mbox{FG IoU$\uparrow$} & mIoU$\uparrow$ & Co-S$\uparrow$ & Co-C$\uparrow$ & CSCS$\downarrow$\\
\hline\hline
Qwen3-VL & Direct & 44.89 & 52.87 & 46.12 & 19.36 & 9.94\\
\cite{bai2025qwen3} & MAD &\textbf{75.74}&\textbf{75.50}&\textbf{58.06}&\textbf{53.99}&\textbf{8.17}\\
\hline
LLaVA & Direct & 31.75 & 42.69 & 38.53 & 5.35 & \textbf{10.56}\\
\cite{liu2024improved} & MAD &\textbf{74.17}&\textbf{70.81}&\textbf{60.62}&\textbf{39.21}&11.43\\
\hline
InternVL & Direct & 43.62 & 50.76 & 48.99 & 20.06 & 9.97\\
\cite{wang2025internvl3} & MAD &\textbf{73.19}&\textbf{73.90}&\textbf{60.58}&\textbf{49.11}&\textbf{8.22}\\
\bottomrule
\end{tabularx}
\endgroup
\end{table}

\textbf{Qualitative results.} Fig.~\ref{fig:qualitative} shows visual comparisons between MAD and other competing methods. MAD produces more complete foreground masks and detects objects missed by competing methods. Our decoupled design preserves object regions while improving the distinction between salient and camouflaged attributes. Our joint predictions show fewer cases of salient objects mislabeled as camouflaged and fewer objects divided into regions with different attribute labels.

\subsection{Comparison across MLLMs}
For the direct baseline, each MLLM predicts object descriptions and attributes. SAM 3 generates masks from the text prompts and the masks are combined according to their confidence scores. Tab.~\ref{tab:composition} shows that MAD improves foreground IoU, joint mIoU, and both coexistence IoUs over this baseline for all tested MLLMs. Compared with the direct baseline, MAD improves foreground IoU by 30.85, 42.42, and 29.57 percentage points for Qwen3-VL, LLaVA, and InternVL, respectively. The corresponding gains in joint mIoU are 22.63, 28.12, and 23.14 percentage points. With LLaVA, MAD achieves higher foreground IoU but lower joint mIoU than with InternVL. Better masks alone therefore do not ensure more accurate attribute recognition. We use Qwen3-VL for the following ablations.

\subsection{Ablation Study}
\textbf{Complementary selection evidence.} Tab.~\ref{tab:selection} shows the results of using multi-cue scoring alone, reference-only selection, and their combination. All variants use the same candidate sources and downstream processing. Multi-cue scoring alone provides a strong baseline. In contrast, reference-only selection performs worse and cannot select a mask for targets without usable reference evidence. DEMS achieves the best results when both types of evidence are combined. These results indicate that multi-cue scoring provides the main basis for mask selection, while reference evidence further improves the selection.

\textbf{Prompt identity in the reliability prior.}
Tab.~\ref{tab:selection} shows how the Count and Pattern reliability priors affect segmentation performance.
The Count variant treats prompt predictions as anonymous votes. Count estimates foreground confidence using only the number of foreground votes. In contrast, Pattern records which prompts cast the votes and uses reference statistics to estimate the reliability of each voting pattern. Both priors use the same reference images. Compared with multi-cue scoring alone, Count reduces performance, whereas Pattern improves it. This contrast supports retaining prompt identity when estimating foreground confidence.

\begin{table}[t]
\caption{Ablation study of DEMS on USC12K using the same candidate masks. Count uses only the number of foreground votes, while Pattern also records which prompts cast these votes. All scores are expressed as percentages (\%).}
\label{tab:selection}\begingroup
\fontsize{8.5}{10}\selectfont
\setlength{\tabcolsep}{1.8pt}
\renewcommand{\arraystretch}{1.17}
\begin{tabularx}{\linewidth}{c|c c|*{4}{>{\centering\arraybackslash}X}}
\toprule
\multirow{2}{*}{\shortstack{Multi-cue\\scoring}}&\multicolumn{2}{c|}{Reliability prior}&\multirow{2}{*}{FG IoU$\uparrow$}&\multirow{2}{*}{mIoU$\uparrow$}&\multirow{2}{*}{Co-S$\uparrow$}&\multirow{2}{*}{Co-C$\uparrow$}\\
\cline{2-3}
&Count&Pattern&&&&\\
\hline\hline
\cmark&\xmark&\xmark&75.45&75.18&57.20&53.29\\
\xmark&\xmark&\cmark&50.75&61.12&37.31&32.89\\
\cmark&\cmark&\xmark&74.84&74.49&57.08&52.45\\
\cmark&\xmark&\cmark&\textbf{75.74}&\textbf{75.50}&\textbf{58.06}&\textbf{53.99}\\
\bottomrule
\end{tabularx}
\endgroup

\end{table}

\begin{table}[!t]
\centering
\caption{Ablation study of RGAA on USC12K. MLLM prior denotes the initial semantic prior. The last row reports direct attribute assignment by the MLLM. All scores are expressed as percentages (\%). The best results are shown in \textbf{bold}.}
\label{tab:attribute}
\begingroup
\fontsize{8.5}{10}\selectfont
\setlength{\tabcolsep}{2pt}
\renewcommand{\arraystretch}{1.17}
\begin{tabularx}{\linewidth}{c c c|c|*{4}{>{\centering\arraybackslash}X}}
\toprule
Object&Context&Relation&\shortstack{MLLM\\prior}&mIoU$\uparrow$&Co-S$\uparrow$&Co-C$\uparrow$&CSCS$\downarrow$\\
\hline\hline
\cmark&\xmark&\xmark&\cmark&73.91&57.38&51.06&9.72\\
\cmark&\cmark&\xmark&\cmark&74.53&57.49&51.59&9.07\\
\cmark&\xmark&\cmark&\cmark&75.41&57.96&53.44&8.22\\
\cmark&\cmark&\cmark&\xmark&74.95&57.76&\textbf{54.07}&9.08\\
\cmark&\cmark&\cmark&\cmark&\textbf{75.50}&\textbf{58.06}&53.99&\textbf{8.17}\\
\hline
\multicolumn{4}{l|}{MLLM-only attribute assignment}&67.42&49.58&28.30&16.46\\
\bottomrule
\end{tabularx}
\endgroup

\end{table}

\textbf{Object--context evidence.} Tab.~\ref{tab:attribute} shows the effects of different combinations of object, context, and relation features on attribute assignment with fixed foreground masks. Using only object features for visual matching lowers joint mIoU and increases attribute confusion. Adding relation features improves performance, supporting the comparison of objects with their surroundings. Direct context matching provides a smaller gain. Context information remains in the relation features even when the direct context branch is removed. These results support using both object appearance and object--context differences for attribute assignment.

\textbf{Semantic prior.}
Tab.~\ref{tab:attribute} shows the effect of the MLLM semantic prior on RGAA performance.
Later semantic checks remain unchanged. Adding the prior improves joint mIoU and reduces confusion between salient and camouflaged objects, with a slight decrease in coexistence camouflaged-object IoU. These results show that MLLM semantic guidance complements visual reference matching and improves overall attribute assignment.

\textbf{Direct attribute assignment.}
Tab.~\ref{tab:attribute} shows the results of RGAA and MLLM-only attribute assignment with the same masks.
In this baseline, the MLLM determines whether each object is salient or camouflaged. Compared with this baseline, MAD improves joint mIoU by 8.08 percentage points and reduces attribute confusion. Because the foreground masks remain fixed, the improvement in joint mIoU reflects more accurate attribute assignment. This supports combining visual reference matching with MLLM semantic guidance rather than relying on MLLM predictions alone.
\FloatBarrier
\section{Conclusion}
In this paper, we propose MAD, which decouples foreground segmentation and attribute assignment to enable more effective training-free JSCOD. DEMS addresses the difficulty of selecting reliable masks from different prompt predictions by combining complementary evidence. RGAA reduces confusion between salient and camouflaged instances through object-context reference matching and semantic guidance. Extensive experiments demonstrate that MAD achieves competitive performance compared to training-based methods. In future work, we plan to extend MAD to video scenes and explore foundation models for more general visual perception and understanding.

\clearpage
\section*{LLM Usage Statement}
We used OpenAI Codex to assist with code modifications and writing refinement. It served as a supporting tool without making substantive contributions to the research ideas, methods, or scientific content. The authors take full responsibility for all aspects of this work.

{\small
  \bibliographystyle{ieeenat_fullname}
  \bibliography{references}
}
\end{document}


\setcounter{page}{11}
\maketitlesupplementary
\appendix
\renewcommand{\theequation}{S\arabic{equation}}
\renewcommand{\thetable}{S\arabic{table}}
\renewcommand{\thefigure}{S\arabic{figure}}

\section{Reference Features and Prompts}
\label{sec:reference}
\subsection{Reference Bank Construction}
We build the reference bank from the USC12K training set.

\textbf{Region construction.}
Within each training image, all annotated pixels of a foreground class form one reference region, even when disconnected. Its context is the annotated background within a dilation of the region. For the background descriptor, we use annotated background around the union of the foreground classes. We use all available background if no foreground is present or if a local background region contains fewer than 64 pixels.

\textbf{Feature pooling.}
We extract patch features using DINOv2 ViT-L/14 with registers. We resize each region to the feature grid by nearest-neighbor interpolation, average its normalized patch features, and normalize the result. The relationship descriptor is the normalized difference between the object and context descriptors. If context is unavailable, only the object descriptor is retained. Each descriptor group also includes its normalized mean.

\subsection{Mask-Level Reference Matching}
For a training reference, we pool context features only from annotated background around the object. For a query mask $M$, we pool over the surrounding ring on the feature grid without excluding pixels that may belong to other objects. Eqs.~(1), (8), and (9) of the main paper define the foreground score $f(M)$, the object, context, and relationship descriptors, and the reference matching scores, respectively. Tab.~\ref{tab:settings} lists the ring radius, number of neighbors, and matching weights.

\subsection{Relation-Guided Prompting}
\label{sec:rgp}
In the \emph{Center + Context} operation in Fig.~3 of the main paper, each DINOv2 grid cell serves as the center. Its context is the normalized mean of the neighboring features in a $5\times5$ window, excluding the center and clipped at image boundaries. The normalized difference between the center and context descriptors represents their relationship.

Let $a\in\{\Sal,\Cam\}$ denote the salient or camouflaged reference class, and let $\bar a$ denote the other class. At grid location $y$, we match the center, context, and relationship descriptors to their respective references in class $a$. We denote the mean of the five highest similarities for each descriptor by $\ell_a^o(y)$, $\ell_a^c(y)$, and $\ell_a^r(y)$, respectively. For the center descriptor, $\ell_{\BG}^o(y)$ and $\ell_{\bar a}^o(y)$ are the corresponding means for background references and object references of the other class. We compute the spatial response $R_a(y)$ as follows:
\begin{equation}
\begin{split}
R_a(y)={}&\ell_a^o(y)+0.25\ell_a^c(y)+0.75\ell_a^r(y)\\
&-0.50\ell_{\BG}^o(y)-0.25\ell_{\bar a}^o(y).
\end{split}
\label{eq:response}
\end{equation}
The response $R_a(y)$ locates candidate regions on the feature grid. In contrast, the reference matching score $v_a(M)$ in Eq.~(9) of the main paper measures how well an entire candidate mask $M$ matches class $a$.

Connected high-response regions are obtained at the 0.88, 0.92, and 0.96 response quantiles. We discard connected regions containing fewer than two patch tokens. Proposal boxes are padded by 35\% and duplicate boxes are suppressed. If no region is retained, we form a proposal around the patch with the highest response. High-response locations within a proposal supply up to three spaced positive points. Background or opposite-class responses outside the proposal supply up to two negative points, with nearby locations considered first. SAM~3 converts these boxes and points into additional masks.

We use at most four proposals per reference class, or two for images with at least 1.5 million pixels or at least three discovered targets. A later pass can generate up to two additional proposals by excluding occupied regions.

\subsection{Text--Box Fusion}
\label{sec:fusion}
For both reference and query images, Fusion constructs $M_F$ from the existing Text and Box masks $M_T$ and $M_B$ without another SAM~3 call.

Starting from a valid Text mask, we restrict possible additions to the Box mask inside the original target box expanded by 8\%, denoted by $R_i^d$ for target $i$. We define the region $D$ eligible for addition as follows:
\begin{equation}
D=(M_B\cap R_i^d)\setminus M_T.
\end{equation}
We add only connected components of $D$ that touch a seven-pixel dilation of $M_T$. Area and spatial checks reject excessive expansion or an invalid text seed. If the Text mask is empty, Fusion may use a separate baseline text mask that does not cast a Text vote. If the Text mask fails the spatial check, Fusion may use the Box mask restricted to the target region. The source package gives the exact limits.

\section{Multi-Cue Scoring and Joint Assignment}
\label{sec:score}
\subsection{Score Terms and Fixed Coefficients}
As in Eq.~(3) of the main paper, we compute the score $s_i(M)$ for assigning mask $M$ to target $i$ as follows:
\begin{equation}
\begin{split}
s_i(M)={}&f(M)+\lambda_u u_i(M)+\lambda_g g_i(M)\\
&+\lambda_q q_i(M)+\lambda_h h_i(M).
\end{split}
\end{equation}
The foreground score $f(M)$ measures how well the appearance of mask $M$ matches foreground references relative to background references. The weights $\lambda_u$, $\lambda_g$, $\lambda_q$, and $\lambda_h$ scale spatial consistency $u_i(M)$, prompt agreement $g_i(M)$, SAM mask quality $q_i(M)$, and the source-specific score adjustment $h_i(M)$, respectively. Tab.~\ref{tab:settings} lists these weights and the spatial-score parameters $\alpha$ and $\kappa$.

\textbf{Prompt agreement.}
The indicators $I_i^D$, $I_i^R$, and $I_i^X$ denote agreement among masks from direct MLLM prompts, among masks from relation-guided point prompts, and between the two sources, respectively. Let $d_D$, $d_R$, and $d_X$ denote the corresponding agreement strengths. We compute $g_i(M)$ as follows:
\begin{equation}
\begin{split}
g_i(M)={}&0.08I_i^D\min(1,(n_D-1)/2)d_D\\
&+0.04I_i^R d_R+0.03I_i^X d_X.
\end{split}
\end{equation}
The count $n_D$ is the number of supporting direct prompt groups. Text and Box each form one group regardless of repeated predictions. Fusion adds no independent group. Direct support $d_D$ is the maximum IoU across direct groups. When both groups support the candidate, $n_D=2$ and the factor $\min(1,(n_D-1)/2)$ equals $0.5$. Valid agreement requires at least two groups with IoU of at least 0.90, association with the target, $u_i(M)\geq0.30$, and a foreground margin within 0.02 of its admission threshold.

For each relation-guided proposal, $d_R$ measures support across its point-prompt groups. It multiplies maximum directional overlap by nonnegative object-feature similarity. Cross-source support $d_X$ is the maximum IoU between a direct prediction and a mask from a relation-guided point prompt. Both terms require support of at least 0.65. Cross-source agreement measures compatible mask geometry and is not restricted to a repeated target description.

\textbf{SAM mask quality.}
When a mask is generated from relation-guided points or from points chosen to exclude occupied regions, we use the SAM~3 mask quality estimate as $q_i(M)$ and clip it to $[0,1]$. Otherwise, $q_i(M)=0$.

\textbf{Source-specific score adjustments.}
We first compute the base score $t_i(M)$ as follows:
\begin{equation}
t_i(M)=f(M)+\lambda_u u_i(M)+\lambda_q q_i(M).
\label{eq:base-score}
\end{equation}
We define the source-specific adjustment $h_i(M)$ as follows:
\begin{equation}
\begin{split}
h_i(M)={}&\max\{t_i(M)+\beta_o O_i,\\
&L_i^{\mathrm{dir}},L_i^{\mathrm{prot}}\}-t_i(M).
\end{split}
\end{equation}
The indicator $O_i$ is one when the candidate is scored for its original target (a source match) and zero otherwise. We set the source-match bonus $\beta_o$ to $0.01$. Let $L_i^{\mathrm{dir}}$ and $L_i^{\mathrm{prot}}$ denote the minimum scores for source-matched direct predictions and protected anchors, respectively. We compute these bounds as follows:
\begin{align}
L_i^{\mathrm{dir}}
  &= 0.01+\lambda_u u_i(M),
  \label{eq:direct-score-bound}\\
L_i^{\mathrm{prot}}
  &= 0.02+\lambda_u u_i(M)+0.08d_D.
  \label{eq:protected-score-bound}
\end{align}
Only applicable bounds enter the maximum that defines $h_i(M)$. A source-matched Text or Fusion mask qualifies as a protected anchor if it has trusted foreground or direct-consensus support and satisfies $u_i(M)\geq0.50$.

A recovered candidate can outrank a protected anchor only if it retains at least 90\% of the anchor, loses at most 0.25 in spatial consistency, has retrieval-point or cross-source consensus, and improves the foreground margin by at least 0.02. Otherwise, its priority is capped below that of the anchor. This prevents a broad recovery proposal from replacing a reliable target mask solely because its whole-region matching score is higher.

\begin{table}[t]
\centering\small
\caption{Fixed reference and scoring settings. The two context radii are measured on the feature grid.}
\label{tab:settings}
\begin{tabular*}{\linewidth}{@{\extracolsep{\fill}}lr}
\toprule
Setting & Value\\
\midrule
DINOv2 image scale / patch size & 518 / 14\\
Reference neighbors $K$ & 5\\
Context / relation weights $\lambda_c,\lambda_r$ & 0.25 / 0.75\\
Candidate context-ring radius & 2\\
Dense local-context radius & 2\\
Box-overlap weight $\alpha$ & 0.70\\
Center-distance decay $\kappa$ & 4\\
Spatial-score weight $\lambda_u$ & 0.10\\
Agreement / adjustment weights $\lambda_g,\lambda_h$ & $1$ / $1$\\
Point-quality weight $\lambda_q$ & 0.02\\
Semantic-prior weight $\eta$ & 0.02\\
\bottomrule
\end{tabular*}
\end{table}

\subsection{Foreground Admission}
Admission thresholds are estimated from background descriptors in the fixed bank. We take at most 2,048 evenly indexed descriptors and pair each with its cyclic predecessor as a synthetic context. Their normalized difference supplies a synthetic relationship descriptor. For background sample $j$, we define the class-$a$ foreground margin $d_a(j)$ as:
\begin{equation}
d_a(j)=v_a(j)-b(j).
\end{equation}
Here, $v_a(j)$ is the reference matching score for class $a$, and $b(j)$ is the background score with sample $j$ excluded. We use the 0.995 quantile of $d_a(j)$ for recovery and the 0.9999 quantile for autonomous or replacement proposals. For consensus-supported autonomous proposals, we use the lower threshold plus 65\% of the gap between them.

\subsection{Assignment, Occupancy, and Conflicts}
\label{sec:assignment}
We maximize the total score over target--candidate pairs by linear assignment. Each target can take at most one candidate, and two targets cannot claim the same candidate. A zero-score null option leaves a target unassigned. A candidate proposed for a different target must meet the association checks, normally a spatial-consistency score of at least 0.35 and at least 25\% coverage of the anchor. IoU of at least 0.95 with the anchor counts as equivalent geometry.

We check two selected masks for conflicts when their intersection covers at least 60\% of the smaller mask. We multiply directional overlap by nonnegative object-feature similarity to distinguish duplicate predictions from distinct overlapping objects. For compatible provisional descriptions, both masks can remain when this overlap--similarity product is below 0.50. Otherwise, the weaker edge is removed and assignment is repeated.

A strong direct anchor and a recovered candidate with incompatible provisional descriptions can both remain only if they match different reference classes most closely, their overlap--similarity product is at most 0.10, and their object-feature similarity is at most 0.65. Otherwise, we remove the recovered pairing. Here the reference classes help distinguish overlapping candidates. RGAA assigns attributes after mask selection. After a priority change, we recompute occupancy so that a replacement cannot take a mask assigned to another target.

\section{Reliability Table and Candidate Re-ranking}
\label{sec:prior}
Tab.~\ref{tab:probabilities} shows why vote count alone is insufficient. On salient references, a Text--Fusion vote without Box has an estimated foreground probability of 0.9937, compared with 0.3213 for a Box--Fusion vote without Text.

\subsection{Eligible Training References}
A target group is eligible if its Text, Box, and Fusion masks are available and the mask selected for that target before re-ranking overlaps exactly one annotated foreground component across the two classes. This component defines the reference target without requiring physical-instance annotations. Pixels of other components are not target positives. Ignored pixels are excluded.

We identified 501 eligible target groups in 449 of the 800 USC12K training images examined. The 449 images comprise 188 salient-only, 148 camouflage-only, and 113 coexistence scenes. The reference list identifies the images and eligible groups per class.

\subsection{Image-Normalized Conditional Frequencies}
Let $z=(t,b,f)\in\{0,1\}^3$ be a voting pattern, where $t$, $b$, and $f$ are the binary Text, Box, and Fusion predictions. For reference class $a\in\{\Sal,\Cam\}$, let $\mathcal R_a$ contain its supporting images. For image $j\in\mathcal R_a$, let $G_j$ be the number of eligible groups of class $a$ and $A_j$ the number of valid image pixels. In group $g\in\{1,\ldots,G_j\}$, let $N_{jg}(z)$ count pixels with pattern $z$ and $N^+_{jg}(z)$ count those belonging to the matched target foreground. We compute the normalized pattern mass $t_j(z)$ and foreground mass $q_j(z)$ as follows:
\begin{equation}
t_j(z)=\frac{\sum_g N_{jg}(z)}{G_jA_j},\qquad
q_j(z)=\frac{\sum_g N^+_{jg}(z)}{G_jA_j}.
\end{equation}
Dividing by $A_j$ and $G_j$ prevents larger images and images with more eligible targets from dominating the estimate. We estimate the foreground probability $\widehat\pi_a(z)$ as follows:
\begin{equation}
\widehat\pi_a(z)=\frac{\sum_{j\in\mathcal R_a}q_j(z)}{\sum_{j\in\mathcal R_a}t_j(z)}.
\end{equation}
We compute the effective support $n_a^{\mathrm{eff}}(z)$ of the same pattern as follows:
\begin{equation}
n_a^{\mathrm{eff}}(z)=\frac{\left(\sum_{j\in\mathcal R_a}t_j(z)\right)^2}{\sum_{j\in\mathcal R_a}t_j(z)^2}.
\end{equation}
These expressions apply to patterns with nonzero support. A pattern has low effective support when most of its normalized pixel count comes from a few reference images.

\subsection{Adjustment of Weakly Supported Patterns}
Fusion is derived from Text and Box predictions. We therefore pool the two Fusion states to obtain a broader estimate for each Text--Box pair, referred to as its parent estimate. For fixed votes $t,b$, we estimate $\widehat\pi_a^{TB}(t,b)$ over reference images $j\in\mathcal R_a$ as~follows:
\begin{equation}
\widehat\pi_a^{TB}(t,b)=
\frac{\sum_j[q_j(t,b,0)+q_j(t,b,1)]}{\sum_j[t_j(t,b,0)+t_j(t,b,1)]}.
\end{equation}
We then compute the final table entry $\pi_a(z)$ as follows:
\begin{equation}
\pi_a(z)=\frac{n_a^{\mathrm{eff}}(z)\widehat\pi_a(z)+\lambda_\pi\widehat\pi_a^{TB}(t,b)}{n_a^{\mathrm{eff}}(z)+\lambda_\pi},
\label{eq:shrinkage}
\end{equation}
where the parent weight $\lambda_\pi=1$ corresponds to one unit of effective support. The entry $\pi_a(z)$ estimates the probability that a pixel with pattern $z$ belongs to the matched target. The lower the support, the more the estimate depends on the Text--Box pair. An unobserved pattern uses the parent estimate if available. If neither estimate is available, we skip the comparison.

\begin{table}[t]
\centering\small
\caption{The fixed foreground-probability table and its effective support. T, B, and F denote Text, Box, and Fusion votes. Sal. and Cam. identify reference populations, not assigned attributes.}
\label{tab:probabilities}
\setlength{\tabcolsep}{4pt}
\begin{tabular}{ccc rrrr}
\toprule
T&B&F&$\pi_{\Sal}$&$n_{\Sal}^{\mathrm{eff}}$&$\pi_{\Cam}$&$n_{\Cam}^{\mathrm{eff}}$\\
\midrule
0&0&0&0.0209&281.34&0.0060&174.71\\
1&0&0&0.9891&2.73&0.3503&1.70\\
0&1&0&0.0888&38.01&0.0173&16.65\\
1&1&0&0.7696&4.80&0.3282&2.96\\
0&0&1&0.6531&36.58&0.1956&7.51\\
1&0&1&0.9937&96.75&0.9746&38.59\\
0&1&1&0.3213&41.77&0.1126&11.15\\
1&1&1&0.9863&105.39&0.9070&75.30\\
\bottomrule
\end{tabular}
\end{table}

\subsection{Continuous Confidence and Priority Updates}
Eqs.~(5)--(7) of the main paper define the continuous confidence map $p_a(x)$, the M-P IoU score $J_a(M)$, and the gain $\Delta(A,B)$. We compare the current mask $A$ only with alternatives $B$ that have a positive, unblocked assignment score for the same target and are not assigned to another target. The masks must overlap, and an interior representative point of their intersection must lie inside the target box.

After deduplicating prompt masks, we skip the comparison if any required Text, Box, or Fusion prediction is missing or ambiguous. A zero M-P IoU denominator gives a score of one. Each assignment permits at most one priority exchange. Recovery can apply the rule again after it updates the candidate pool.

\subsection{Count and Pattern Ablation Definitions}
\label{sec:count-definition}
Count and Pattern in Tab.~4 of the main paper use the same reference groups. Let $k=t+b+f$ be the number of foreground votes in pattern $z=(t,b,f)$, and let $\mathcal Z_k$ contain the patterns with count $k$. We compute the count-conditioned entry $\pi_a^{\mathrm{Count}}(k)$ as follows:
\begin{equation}
\pi_a^{\mathrm{Count}}(k)=
\frac{\sum_{j\in\mathcal R_a}\sum_{z\in\mathcal Z_k}q_j(z)}
{\sum_{j\in\mathcal R_a}\sum_{z\in\mathcal Z_k}t_j(z)}.
\label{eq:count}
\end{equation}
Tab.~\ref{tab:count-probabilities} reports the pooled estimates for Count. With the same candidates, assignment constraints, and subsequent processing, Pattern outperforms Count in Tab.~4 of the main paper. The comparison tests the combined effect of retaining prompt identity and adjusting estimates with low effective support using Eq.~\eqref{eq:shrinkage}.

\begin{table}[t]
\centering\small
\caption{Count probabilities from the same reference population. These are raw pooled frequencies without the Pattern weak-support adjustment.}
\label{tab:count-probabilities}
\begin{tabular}{ccc}
\toprule
Foreground votes & Sal. & Cam.\\
\midrule
0&0.020853&0.005987\\
1&0.186477&0.075512\\
2&0.956911&0.771557\\
3&0.986254&0.907050\\
\bottomrule
\end{tabular}
\end{table}

\subsection{Reference-Only Selection and Availability}
\label{sec:reference-only}
The reference-only control in Tab.~4 of the main paper replaces the positive utility of each admitted target--candidate edge by a reference score $U_i^{\mathrm{ref}}(M)$ defined as follows:
\begin{equation}
U_i^{\mathrm{ref}}(M)=\min_{a\in\{\Sal,\Cam\}}J_a(M).
\label{eq:reference-only}
\end{equation}
The original prompt masks for target $i$ define both confidence maps. The reference utility ranks the admitted candidates, without a further priority exchange. Admission, geometric and ownership constraints, and conflict resolution are unchanged. A null assignment has zero utility.

Missing or ambiguous prompt masks and unknown table entries give zero utility. At initial assignment, only about 40\% of target slots with an admitted candidate had a reference score. The others lacked an unambiguous Text mask. Reference-only selection can therefore leave targets unassigned where full MAD can still use multi-cue scoring.

\section{Attribute Decisions and Complete Inference}
\label{sec:attribute}
\subsection{Semantic Prior and Near-Tie Retention}
The MLLM supplies an attribute $\widetilde a$ and an uncalibrated confidence $c\in[0,1]$. Eq.~(10) of the main paper adds $\eta[2c-1]_+$ only to the score of the declared attribute, where $\eta=0.02$ is the semantic-prior weight and $[t]_+=\max(0,t)$ denotes the positive part of $t$. Neither attribute receives a bonus if $c\leq0.5$ or the declared attribute is unknown.

Let $a^\star$ maximize the adjusted score $\widetilde v_a(M)$. If $a^\star\neq\widetilde a$, we retain the declared attribute only when three conditions hold. We define these conditions as follows:
\begin{equation}
\begin{split}
c&\geq0.85,\\
\widetilde v_{a^\star}(M)-\widetilde v_{\widetilde a}(M)&\leq0.01,\\
u_i(M)&\geq0.50.
\end{split}
\end{equation}
$u_i(M)$ measures target--mask spatial consistency. Unless the MLLM is confident, the scores are close, and the mask is spatially consistent with the target, we assign $a^\star$.

\subsection{Recovery, Screening, and Completion}
\label{sec:completion}
Tab.~\ref{tab:complete-flow} distinguishes proposals that extend an existing mask from those that introduce a new object.

\begin{table*}[t]
\centering\small
\caption{Mask selection and attribute assignment at each stage of MAD.}
\label{tab:complete-flow}
\setlength{\tabcolsep}{4pt}
\begin{tabular}{@{}p{0.21\textwidth}p{0.38\textwidth}p{\dimexpr0.41\textwidth-4\tabcolsep\relax}@{}}
\toprule
Stage & Mask operation & Attribute operation\\
\midrule
Discovery and prompting & SAM~3 generates masks from MLLM text and box prompts and from relation-guided prompts. & MLLM attribute predictions are provisional.\\
Initial selection & Multi-cue scoring, reliability-guided re-ranking, and conflict-aware assignment select candidate masks. & RGAA assigns attributes to selected candidates.\\
Foreground recovery & Additional reference-guided candidates are considered under the assignment constraints. & A restored object receives a semantic check. A valid attribute prediction can update its provisional label.\\
Crop screening & Local reference matching and constrained reassignment screen the proposed region while other masks remain fixed. & A new object requires a valid semantic attribute and an explicit foreground response.\\
Local completion & Local retrieval prompts SAM~3. The added region must pass local screening, constrained reassignment, and the final foreground check. & Extensions preserve the existing object label. New objects receive a semantic attribute label.\\
Final composition & Accepted additions are merged without overwriting retained foreground pixels. & Previously retained labels remain fixed.\\
\bottomrule
\end{tabular}
\end{table*}

\begin{table}[!t]
\centering\small
\setlength{\tabcolsep}{2pt}
\caption{Ablations on the USC12K test set. BG FPR is the percentage of ground-truth background classified as foreground. IoUs are also percentages. The best value in each column is shown in \textbf{bold}. The final row reports the prediction immediately before local completion in the same run.}
\label{tab:pipeline-controls}
\begin{tabular*}{\linewidth}{@{\extracolsep{\fill}}>{\raggedright\arraybackslash}p{0.30\linewidth}rrrrr@{}}
\toprule
Configuration & FG IoU$\uparrow$ & mIoU$\uparrow$ & Co-S$\uparrow$ & Co-C$\uparrow$ & BG FPR$\downarrow$\\
\midrule
Complete MAD & \textbf{75.74} & \textbf{75.50} & \textbf{58.06} & \textbf{53.99} & 1.16\\
Salient references only for re-ranking & 75.49 & 75.27 & 57.92 & 53.11 & 1.31\\
Without initial RGP points & 74.69 & 74.83 & 56.31 & 52.41 & 1.23\\
Without occupancy repair & 75.17 & 75.29 & 57.91 & 53.30 & 1.14\\
Before local completion & 73.47 & 74.53 & 56.89 & 52.62 & \textbf{1.06}\\
\bottomrule
\end{tabular*}
\end{table}

\begin{table}[t]
\centering\small
\caption{Foreground errors of the complete method. Each percentage uses ground-truth pixels of the indicated attribute and scene group as its denominator. Missed pixels are predicted as background. Wrong-attribute pixels are assigned the other foreground class.}
\label{tab:errors}
\begin{tabular*}{\linewidth}{@{\extracolsep{\fill}}lrr}
\toprule
Target population & Missed & Wrong attr.\\
\midrule
Sal. in salient-only & 10.23 & 6.26\\
Sal. in coexistence & 32.59 & 3.58\\
Cam. in camouflage-only & 11.23 & 8.26\\
Cam. in coexistence & 16.47 & 17.94\\
\bottomrule
\end{tabular*}
\end{table}

\begin{table*}[t]
\centering\small
\caption{Single-task segmentation using the union of the MAD foreground masks. FG IoU is a percentage. Other metrics range from 0 to 1. Overlap counts refer to exact RGB matches with the USC12K training and test splits, respectively.}
\label{tab:external}
\begin{tabular*}{\linewidth}{@{\extracolsep{\fill}}lrrrrrrr}
\toprule
Dataset & Images & \shortstack{Overlap with USC12K\\(train / test)} & FG IoU$\uparrow$ & $S_\alpha\uparrow$ & $F_\beta^\omega\uparrow$ & $E_\phi^{\mathrm{mean}}\uparrow$ & MAE$\downarrow$\\
\midrule
ECSSD & 1,000 & 0 / 0 & 86.88 & 0.9120 & 0.9031 & 0.9425 & 0.0330\\
DUTS-TE & 5,019 & 1 / 675 & 81.24 & 0.8951 & 0.8567 & 0.9336 & 0.0312\\
CHAMELEON & 76 & 0 / 3 & 85.94 & 0.8964 & 0.8586 & 0.9305 & 0.0219\\
CAMO & 250 & 1 / 241 & 72.35 & 0.8631 & 0.8229 & 0.9115 & 0.0502\\
COD10K (camouflaged subset) & 2,026 & 3 / 750 & 77.48 & 0.8765 & 0.8121 & 0.9256 & 0.0241\\
\bottomrule
\end{tabular*}
\end{table*}

\textbf{Local reference memory.}
Crop screening and local completion draw reference regions from the USC12K training images listed in the accompanying calibration set. Each reference region $R$ is a candidate mask generated by relation-guided prompting on a calibration image. We use the training annotation to compute $\rho(R)$, the fraction of valid pixels inside $R$ labeled salient or camouflaged.

\textbf{Candidate-local estimation.}
Let $P$ be a proposed mask, $O$ the currently occupied foreground, and $A=P\setminus O$ its newly added region. The image crop is the bounding box of $P$, padded by 25\% of its width and height on each side and clipped to the image. DINOv2 encodes this RGB crop at the 518-pixel scale. Each feature cell is weighted by the fraction of its area covered by $A$. Their weighted mean, followed by normalization, gives the descriptor $d(A)$. For ordinary crop screening, the same operation pools the full proposed region instead of $A$. Reference regions use the corresponding crop and pooling procedure.

For each reference image, we retain only its region with the highest cosine similarity to $d(A)$. The five highest-similarity regions from five distinct images form $\mathcal N_5(A)$. We estimate the foreground fraction $\widehat\rho(A)$ as follows:
\begin{equation}
\widehat\rho(A)=\frac{1}{5}\sum_{R\in\mathcal N_5(A)}\rho(R).
\label{eq:region-fraction}
\end{equation}
We require $\widehat\rho>0.5$ on the full proposed region for crop screening and on the nonempty added region $A$ for completion. Thus, a good match for an existing object does not by itself justify extending its mask.

\textbf{Completion proposal.}
Local retrieval searches for foreground outside the selected masks. Each valid DINOv2 cell from the calibration images that supplied reference regions is paired with its annotated foreground fraction. At each query cell, we keep the best patch from each reference image and average the fractions of the five best matches from distinct images. Connected cells with estimates above 0.5 and some unoccupied area form proposals. We select the component with the largest sum of positive margins weighted by unoccupied area. An interior cell provides a positive point. The box extends the component by one feature cell, and up to four low-response points in the adjacent outer strips provide negative prompts for SAM~3.

\textbf{Admission and attributes.}
An addition must pass the reference-fraction test and constrained reassignment without changing any other selected instance. Crop screening and local completion require explicit foreground confirmation. A new object also needs a valid semantic attribute, whereas an extension inherits the existing label. Geometry recovery rejects an explicit scene-context response.

We form the initial label map by taking the union of the RGAA masks within each class. Pixels in both unions are labeled camouflaged, without changing either instance label. Pixels in neither union are background. Later additions cannot overwrite retained foreground labels.

\subsection{Scope of Attribute Ablations}
In the MLLM-only control in Tab.~5 of the main paper, the MLLM replaces RGAA only for masks originally labeled by RGAA. All attribute ablations keep the final masks and processing stages fixed. Extensions of an existing object inherit its recomputed label. Objects introduced by crop screening or local completion retain their recorded semantic labels, and separately restored foreground retains its recorded attribute.

Removing direct context matching leaves context information in the relationship descriptor. Without the initial MLLM prior, the larger visual score determines the attribute, including near ties. Later semantic checks remain unchanged. Unlike the MLLM-only control, the direct baseline in Sec.~\ref{sec:mllm} also generates its own masks.

\section{Additional Analyses on USC12K}
\label{sec:experiments}
Test annotations are used only for evaluation. We evaluate predictions on the official $352\times352$ grid, excluding invalid labels. FG IoU treats both object classes as foreground. Joint mIoU averages the background, salient, and camouflaged IoUs. Co-S and Co-C denote salient and camouflaged IoU in coexistence scenes.

\subsection{Reference Classes for Re-ranking}
Tab.~\ref{tab:pipeline-controls} compares re-ranking rules with the same reliability table and candidate pairs. Requiring a replacement to improve both reference scores rather than the salient score alone gives higher camouflaged-object IoU in coexistence scenes and higher joint mIoU.

\subsection{Candidate Generation and Complete-Pipeline Controls}
\begin{table}[!t]
\centering\small
\caption{DUTS-TE comparison. MDSAM and RAG-SEG results are author-reported for the 512-pixel MDSAM configuration and the RAG-SEG SOD reference dictionary, respectively. RAG-SEG is a preprint. A dash denotes an unreported measure. Bold indicates the best reported value in each column.}
\label{tab:duts-comparison}
\setlength{\tabcolsep}{1.5pt}
\begin{tabular*}{\linewidth}{@{\extracolsep{\fill}}lrrrrr@{}}
\toprule
Method and data & $S_\alpha\uparrow$ & $F_\beta^\omega\uparrow$ & $F_\beta^{\max}\uparrow$ & $E_\phi^{\mathrm{mean}}\uparrow$ & MAE$\downarrow$\\
\midrule
\multicolumn{6}{l}{\emph{Task-specific supervised training}}\\
\shortstack[l]{MDSAM~\cite{gao2024multi}\\DUTS-TR training} & \textbf{0.920} & -- & \textbf{0.937} & \textbf{0.949} & \textbf{0.024}\\
\midrule
\multicolumn{6}{l}{\emph{Frozen-model inference with annotated references}}\\
\shortstack[l]{RAG-SEG~\cite{liu2025first}\\DUTS-TR references} & 0.8974 & \textbf{0.8701} & -- & 0.9331 & 0.0315\\
\shortstack[l]{MAD\\USC12K references} & 0.8951 & 0.8567 & 0.8784 & 0.9336 & 0.0312\\
\bottomrule
\end{tabular*}
\end{table}

As shown in Tab.~\ref{tab:pipeline-controls}, local completion recovers missed foreground, raising FG IoU from 73.47\% to 75.74\%.

Removing the initial relation-guided point prompts lowers both coexistence IoUs. Repairing occupancy conflicts improves FG IoU but also admits more background.

\subsection{Missed Foreground and Attribute Confusion}
Tab.~\ref{tab:errors} shows that in coexistence scenes, salient pixels are much more often missed as background than mislabeled as camouflaged. For camouflaged pixels in the same scenes, the two errors occur at similar rates.

\section{Evaluation on Additional Datasets}
\label{sec:external}
\subsection{Fixed-Method Evaluation Protocol}
\begin{table*}[!t]
\centering\small
\setlength{\tabcolsep}{2pt}
\caption{Foreground segmentation on the camouflaged-object subset of the COD10K test set. We evaluate the released EASE (HQ-SAM) masks and the MAD foreground union at the annotation resolution. FG IoU is a percentage.}
\label{tab:cod10k-comparison}
\begin{tabular*}{\linewidth}{@{\extracolsep{\fill}}lrrrrr@{}}
\toprule
Method & FG IoU$\uparrow$ & $S_\alpha\uparrow$ & $F_\beta^\omega\uparrow$ & $E_\phi^{\mathrm{mean}}\uparrow$ & MAE$\downarrow$\\
\midrule
EASE~\cite{du2025shift} & 76.50 & 0.8656 & \textbf{0.8216} & 0.9181 & \textbf{0.0229}\\
MAD & \textbf{77.48} & \textbf{0.8765} & 0.8121 & \textbf{0.9256} & 0.0241\\
\bottomrule
\end{tabular*}
\end{table*}

\begin{table*}[t]
\centering\small
\setlength{\tabcolsep}{4pt}
\caption{MLLM input and decoding settings. Sampling parameters apply to discovery in MAD. Token limits are per call.}
\label{tab:decoding}
\begin{tabular}{@{}p{0.20\textwidth}p{0.22\textwidth}p{0.21\textwidth}p{0.31\textwidth}@{}}
\toprule
Call or setting & Qwen3-VL-8B & LLaVA-1.5-13B & InternVL3.5-8B\\
\midrule
MAD discovery & Sampling, 512 tokens & Sampling, 512 tokens & Sampling, 512 tokens\\
Sampling parameters & $T=0.7$, top-$p=0.8$, top-$k=20$ & $T=0.7$, top-$p=0.8$, top-$k=20$ & $T=0.7$, top-$p=0.8$, top-$k=20$\\
Later role and attribute checks & Greedy, 512 tokens & Greedy, 512 tokens & Greedy, 512 tokens\\
Direct-baseline discovery & Greedy, 1,024 tokens & Greedy, 1,024 tokens & Greedy, 1,024 tokens\\
Model precision & bfloat16 & float16 & bfloat16\\
Image adapter & Released processor. Direct baseline caps image area at $512^2$ pixels. & Released image processor and \texttt{llava\_v1} template, with CLIP ViT-L/14 at 336 pixels. & Dynamic 448-pixel tiles, up to 12 tiles and an additional thumbnail for a multi-tile image.\\
Discovery box coordinates & $[0,1000]$ xyxy & $[0,1]$ xyxy & $[0,1]$ xyxy\\
\bottomrule
\end{tabular}
\end{table*}

We keep the USC12K reference bank, reliability table, model weights, and decision settings fixed on the ECSSD~\cite{shi2016hierarchical}, DUTS-TE~\cite{wang2017learning}, CHAMELEON~\cite{skurowski2018animal}, and CAMO~\cite{le2019anabranch} test sets and on the camouflaged-object subset of the COD10K~\cite{fan2020camouflaged} test set. For these single-task benchmarks, the final binary foreground mask is the union of the salient and camouflaged masks.

Tab.~\ref{tab:external} reports FG IoU, structure measure $S_\alpha$, weighted F-measure $F_\beta^\omega$, mean E-measure $E_\phi^{\mathrm{mean}}$, and mean absolute error (MAE). At the annotation resolution, we pool pixel counts across the dataset for FG IoU and average per-image scores for the other metrics.

We retain the standard test splits, including exact RGB matches with the USC12K training or test images.

\subsection{Results and Benchmark Comparison}
On DUTS-TE, MAD and RAG-SEG give similar mean E-measure and MAE, while RAG-SEG has higher structure measure and weighted F-measure. As shown in Tab.~\ref{tab:duts-comparison}, MDSAM reports higher
$S_\alpha$ and $E_\phi^{\mathrm{mean}}$ and lower MAE than MAD.

On COD10K, MAD achieves higher FG IoU, structure measure, and mean E-measure than EASE, while EASE achieves higher weighted F-measure and lower MAE, as shown in Tab.~\ref{tab:cod10k-comparison}.

\section{MLLM Prompts and Direct Baselines}
\label{sec:mllm}
\subsection{Inputs and Decoding}
For the backbone comparison in Tab.~3 of the main paper, we replace Qwen3-VL-8B-Instruct with LLaVA-1.5-13B or InternVL3.5-8B. All models remain frozen. SAM~3, DINOv2, the reference bank, the reliability table estimated with Qwen3-VL, and all decision thresholds remain fixed.

On the unmarked RGB image, the first pass lists visible instances without assigning attributes. Given this list and the image, the second pass describes each target and proposes an attribute. Conditional inventory and box checks use the preceding response or marked proposal boxes.

For the post-mask checks in Sec.~\ref{sec:completion}, the model receives two copies of the original scene and a third view highlighting the candidate. One call asks whether the marked object is foreground or part of the scene context. A separate call asks whether it stands out from or blends into its surroundings. Both allow an uncertain response.

Tab.~\ref{tab:decoding} gives the decoding settings and box coordinate conventions. We convert all boxes to image coordinates before prompting SAM~3. The source package includes the full prompts.

\subsection{Direct MLLM--SAM~3 Composition}
All three direct baselines use the same task prompt. The MLLM describes each object and labels it salient or camouflaged. SAM~3 receives only the object description as a text prompt. Neither reference-guided mask selection nor subsequent attribute assignment is applied.

Within each class, a pixel takes the highest SAM~3 score among the masks covering it. The class with the higher positive score wins. A positive tie is labeled salient, and a pixel with no positive score remains background.

{\small
\bibliographystyle{ieeenat_fullname}
\bibliography{supplement_refs}
}